\pdfoutput=1
\documentclass[10pt,twocolumn,letterpaper]{article}

\usepackage[pagenumbers]{cvpr}
\usepackage[T1]{fontenc}
\usepackage[utf8]{inputenc}

\usepackage{amsmath}
\usepackage{amssymb}
\usepackage{booktabs}
\usepackage{multirow}
\usepackage{tabularx}
\usepackage{colortbl}

\definecolor{jevgray}{gray}{0.9}

\definecolor{cvprblue}{rgb}{0.21,0.49,0.74}
\usepackage[pagebackref,breaklinks,colorlinks,allcolors=cvprblue]{hyperref}

\hypersetup{
    pdftitle={JevAgent: Bringing Decision Models into Agent Systems},
    pdfauthor={Tao Zhang, Ziqi Zhang, Zongyang Ma, Kang Rong, Yuxin Yang, Nian Liu, Bing Li, Chunfeng Yuan, Dongnuan Cai, Yifan Sun, Fengyun Rao, Jing Lyu, Weiming Hu}
}

\def\confName{CVPR}
\def\confYear{2027}

\title{JevAgent: Bringing Decision Models into Agent Systems}

\author{
Tao Zhang$^{1,2}$ \quad
Ziqi Zhang$^{1}$ \quad
Zongyang Ma$^{1}$ \quad
Kang Rong$^{3}$ \quad
Yuxin Yang$^{1,2}$ \\[2pt]
Nian Liu$^{2}$ \quad
Bing Li$^{1}$ \quad
Chunfeng Yuan$^{1}$ \quad
Dongnuan Cai$^{3}$ \\[2pt]
Yifan Sun$^{3}$ \quad
Fengyun Rao$^{3}$ \quad
Jing Lyu$^{3}$ \quad
Weiming Hu$^{1}$ \\[6pt]
{\small $^{1}$Institute of Automation, Chinese Academy of Sciences \quad
$^{2}$University of the Chinese Academy of Sciences \quad
$^{3}$Tencent} \\[6pt]
{\small
  \href{https://github.com/taoszhang/JevAgent}{\raisebox{-0.22ex}{\includegraphics[height=1.15em]{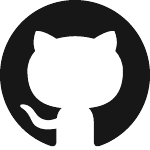}}\hspace{4pt}\textbf{GitHub}}
  \qquad\quad
  \href{https://huggingface.co/collections/taoszhang/jevagent-6b1bb9b632b1485952849ebf}{\raisebox{-0.25ex}{\includegraphics[height=1.22em]{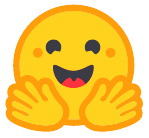}}\hspace{4pt}\textbf{Hugging Face}}
}
}

\begin{document}
\maketitle
\begin{abstract}
Existing agent systems typically make decisions in a System~2-like manner, relying on Large Language Models to generate a chain of thought before predicting the next action, and the latency of sequential token generation restricts their applicability to tasks that demand rapid responses. To investigate whether agents can respond quickly while performing long-horizon tasks effectively, we propose JevAgent, which for the first time introduces Jev to select the next action in an interactive environment through a single forward pass, emulating System~1 decision-making. We first build Jev by replacing the vocabulary prediction head of a pretrained Vision–Language Model with a linear decision head. Then the Jev model is fine-tuned on general vision-language understanding tasks to develop preliminary decision-making capabilities, and further trained on single step decisions from expert trajectories to adapt interactive tasks. Finally, reinforcement learning is applied using task-level rewards to improve long-horizon sequential action selection, with importance sampling over decision steps to reduce the computational cost of policy updates. Extensive experiments show that JevAgent ranks first in four of the six BALROG games, and also outperforms leading mobile GUI agents in step accuracy on AndroidControl and task success rate on AndroidWorld. These results highlight the potential of Jev-based agent systems for interactive tasks.
\end{abstract}

\section{Introduction}
\label{sec:intro}

\begin{figure}[t]
    \centering
    \includegraphics[width=\columnwidth]{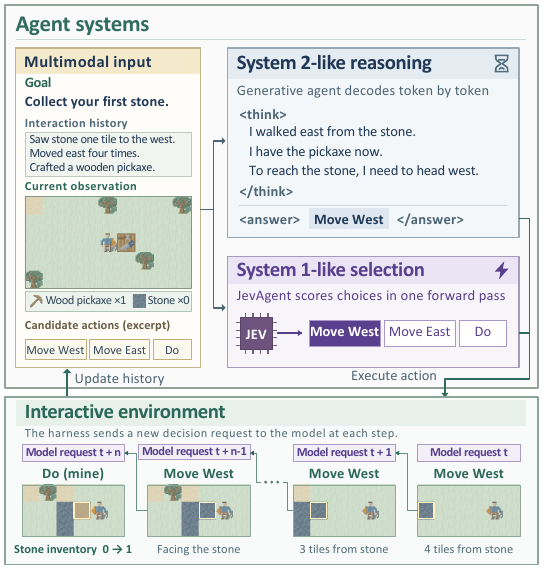}
    \caption{\textbf{Two decision paradigms in agent systems.} A System~2-like agent generates reasoning autoregressively before each action, whereas JevAgent directly selects among candidate actions in a single forward pass (System~1-like). The harness executes the selected action and incorporates environment feedback into the next decision request.}
    \label{fig:jevagent_concept}
\end{figure}

Agent systems have advanced rapidly recently and been widely applied to tasks requiring sustained interaction with environments, including interactive games~\cite{wang2023voyager}, GUI operation~\cite{rawles2025androidworld,xie2024osworld}, and web navigation~\cite{yao2022webshop}.
The key step to these tasks is deciding the next action based on the current observations and  historic context. 
Current systems typically use Large Language Models to make this decision through a System~2-like deliberative process~\cite{evans2013dual} in Figure \ref{fig:jevagent_concept}, \ie, generating detailed Chains of Thoughts (CoTs) before issuing commands~\cite{wei2022chain,yao2022react}.
Although this approach can provide reliable decision interpretation, the autoregressive decoding of long CoTs incurs substantial latency, limiting its applicability in scenes that require rapid responses~\cite{aggarwal2026optimalthinkingbench}.
This challenge raises the question of whether agents can be built in a System~1-like, intuitive paradigm in Figure \ref{fig:jevagent_concept}  that enables quick decisions without explicit intermediate reasoning.

The recently introduced Jev model~\cite{almeida2026jev,geuter2026releasing} directly selects an answer from the given options in a single forward pass, and it can be readily integrated into agent systems as a standalone decision plug-in, making it possible to construct System~1 agents.
Despite this potential, Jev’s decision-making capabilities must be further strengthened to support long-horizon interaction tasks, both in selecting the appropriate action at each step and making successive choices that serve the final goal.
Specifically, accurate single-step decisions rely on the ability to interpret textual and visual evidence in the current observation, while successful task execution also requires accounting for how each action affects subsequent interactions and the final outcome.

To this end, we introduce JevAgent, the first agent system that takes Jev as the core decision model.
We begin by replacing a pretrained Vision Language Model’s vocabulary prediction head with a linear decision head that scores candidate actions, then train the resulting Jev model in two progressive stages.
The first stage uses two rounds of supervised fine-tuning for single-step agent adaptation. 
The initial round  uses general-purpose text and visual reasoning tasks reformulated as candidate-selection problems to develop Jev-Base, a foundation model with strong multimodal understanding.
The second round adapts Jev-Base to specific interactive tasks through single-step examples drawn from expert trajectories, teaching it to choose the next action given the current observation and interaction history.
Subsequently, training proceeds to reinforcement learning for task-level decision-making, with episode-level rewards from the fine-tuned model’s interactions with the environment serving as the training signal. 
Gradients are computed only on sampled important steps, avoiding the cost of full-trajectory backpropagation and making long-horizon policy optimization feasible with limited computational resources.
The obtained model is integrated with a harness to form the complete JevAgent system.

We build JevAgent by modifying the architecture of Qwen3.8-27B and perform the designed training process.
To evaluate our approach comprehensively, we assess JevAgent’s single-step decision accuracy and long-horizon task performance on multiple game and mobile GUI operation benchmarks, as well as Jev-Base’s general decision-making ability on Decision Index v0.3.
On the gaming benchmark BALROG, JevAgent achieves the highest score in four of the six games, outperforming the leading task-adapted agents AutoMem and TAME by 35.00 on MiniHack and 23.64 on Crafter, while remaining competitive with agents built on more capable models such as GPT-6-Astra-Max.
On mobile GUI benchmarks, JevAgent achieves gains of 0.25 in step accuracy over MobileRL-SFT on AndroidControl and 2.56 in task success rate over MobileRL on AndroidWorld.
As a foundation model obtained at an intermediate stage of training, Jev-Base achieves higher overall text and vision scores on Decision Index v0.3 than Qwen3.8-27B-SFT under the same data conditions, and also surpasses the reference model PPLX-v1.1.
These results demonstrate the effectiveness of our approach and suggest that intuitive decision-making can be competitive on long-horizon agent tasks.
Our contributions are threefold.

\begin{itemize}
    \item We introduce JevAgent, a complete agent system built around a decision model for action selection and a harness for sustained environment interaction.

    \item We design a complete training pipeline spanning general decision learning, supervised adaptation using expert trajectories, and episode-level RL, with importance-sampled updates that reduce policy update costs without introducing additional gradient bias.

    \item Extensive experiments show that JevAgent achieves state-of-the-art performance on multiple game and mobile GUI tasks, demonstrating the applicability of agents built on decision models across diverse interactive settings.
\end{itemize}
\begin{figure*}[t]
    \centering
    \includegraphics[width=\textwidth]{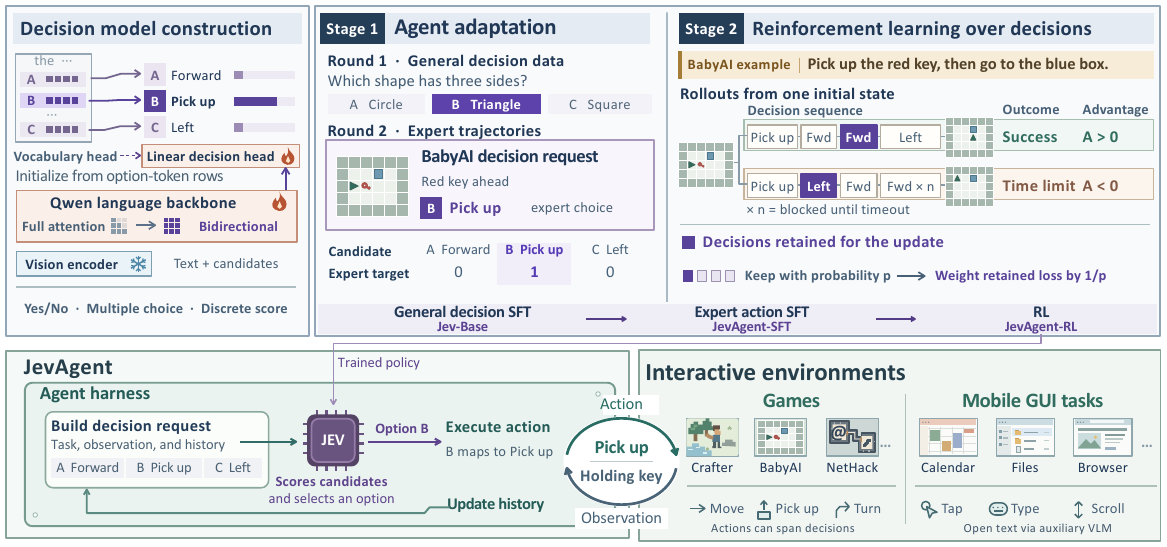}
    \caption{\textbf{Overview of JevAgent.} A pretrained vision--language model is converted into a candidate-selection policy and trained through general decision SFT, expert action SFT, and episode-level RL with importance-sampled updates (top). The harness constructs decision requests, maps model selections to executable actions, and updates the interaction history in game and mobile GUI environments (bottom).}
    \label{fig:jevagent_overview}
\end{figure*}

\section{Related Work}
\label{sec:related_work}

\paragraph{LLM-based Agents.}
Early LLM-based agents, such as ReAct~\cite{yao2022react}, Reflexion~\cite{shinn2023reflexion}, and Voyager~\cite{wang2023voyager}, establish interactive workflows through tool use, feedback, and memory. Subsequent research advances agent capabilities through system design and policy training. For system design, AutoGen~\cite{wu2023autogen} and MetaGPT~\cite{hong2024metagpt} organize multi-agent collaboration through communication and structured workflows, while SWE-agent~\cite{yang2024swe} develops specialized agent-computer interfaces. More recently, ADAS~\cite{hu2025automated} and AFlow~\cite{zhang2025aflow} explore automated agent and workflow optimization. For policy training, FireAct~\cite{chen2023fireact} and AgentTuning~\cite{zeng2024agenttuning} improve agent capabilities through trajectory-based fine-tuning, while AgentOhana~\cite{zhang2024agentohana} and AgentGym~\cite{xi2025agentgym} support learning across diverse interactive tasks. In multimodal environments, ShowUI~\cite{lin2025showui}, UI-TARS~\cite{qin2025ui}, and Aguvis~\cite{xu2024aguvis} further develop vision--language agents for GUI interaction. Building on these advances in agent systems and policy learning, JevAgent focuses on training a direct decision policy for candidate action selection within an agent framework.

\paragraph{Decision Models and Action Selection.}
Jev~\cite{almeida2026jev} introduces a decision modeling paradigm that directly predicts probability distributions over predefined options without autoregressive generation. Building on this formulation, recent research explores different approaches to obtaining decision capabilities from pretrained models. LLM2Jev~\cite{li2026llm2jev} and InnerJev~\cite{geuter2026releasing} investigate extracting candidate probabilities from language models and improving decision performance through fine-tuning, while PPLX Decider~\cite{pplx_decider} and Intern-Decision~\cite{zhu2026intern} explore specialized decision readouts and structured prediction mechanisms. These studies primarily focus on decision modeling and learning under given inputs. Meanwhile, candidate-based action selection has been extended to interactive agents, with Jev-Mobile~\cite{zhang2026jev} integrating Jev for GUI action execution and V-Droid~\cite{dai2026v} training a verifier to evaluate candidate actions. JevAgent focuses on learning a general decision policy for sustained agent interactions, incorporating task-specific adaptation and optimization from episode-level feedback.

\paragraph{Reinforcement Learning for Agents.}
Training LLM agents over long interaction horizons presents challenges in learning from delayed feedback, maintaining optimization stability, and controlling computational costs~\cite{zhou2024archer,wang2025ragen,xi2025agentgymrl,wang2026ragen}. Representative approaches include hierarchical multi-turn reinforcement learning in ArCHer~\cite{zhou2024archer}, environment-based policy training in DigiRL~\cite{bai2024digirl} and WebRL~\cite{qi2025webrl}, and long-horizon agent optimization in AgentGym-RL~\cite{xi2025agentgymrl}. To improve training effectiveness, WebRL and MobileRL~\cite{xu2026mobilerl} employ curriculum learning and adaptive sampling, while RAGEN and RAGEN-2 investigate training instability and improve optimization through trajectory filtering~\cite{wang2025ragen,wang2026ragen}. DAPO~\cite{yu2026dapo} similarly filters rollout groups with uniform rewards to maintain effective learning signals. To reduce policy update costs, Beyond the 80/20 Rule~\cite{wang2026beyond} focuses updates on high-entropy tokens, while NAT~\cite{sang2026not} studies unbiased token subsampling, building on principles related to importance sampling in stochastic optimization~\cite{zhao2015stochastic,katharopoulos2018not}. JevAgent instead studies efficient policy optimization directly over candidate decisions in long-horizon agent interactions.

\section{Method}
\label{sec:method}

As shown in Figure~\ref{fig:jevagent_overview}, JevAgent consists of a decision model built from a pretrained vision--language model and a harness for environment interaction. The harness constructs decision requests, maps model selections to executable actions, and incorporates new observations into subsequent requests. Training comprises two rounds of supervised fine-tuning followed by reinforcement learning. The first develops general decision-making ability on text and vision tasks, yielding \textbf{Jev-Base}. The second adapts Jev-Base to action selection using interaction demonstrations, yielding \textbf{JevAgent-SFT}. Reinforcement learning optimizes this policy using episode-level rewards from its own interactions. To reduce update cost, we subsample environment actions and correct for unequal inclusion probabilities.

\subsection{Decision Modeling}
\label{sec:jev_construction}

Each decision request consists of the available context $s$, a question $q$, and an ordered candidate list $\mathcal{A}=(a_1,\ldots,a_K)$. We format these components into a single model input $x$.
We construct the decision model from a pretrained vision--language model by replacing its vocabulary prediction head with a bias-free linear decision head~\cite{pplx_decider}. Each row of the decision head corresponds to a position in the candidate list. We initialize each row from the vocabulary-head row associated with the label token that identifies the corresponding candidate position in the formatted input. In the backbone, we remove causal masking from the full-attention layers while retaining padding masks, and leave the computation of the linear-attention layers unchanged.
Let $\mathbf{h}$ denote the hidden state at the last non-padding position, and let $\mathbf{w}_k^\top$ denote the $k$-th row of the decision head. The score for candidate $a_k$ is $z_k=\mathbf{w}_k^\top\mathbf{h}$. For a request with $K$ candidates, only the first $K$ outputs are used as candidate scores. A softmax over these scores defines the decision policy
\begin{equation}
    \pi_\theta(a_k \mid x)
    = \frac{\exp(z_k)}{\sum_{j=1}^{K}\exp(z_j)},
    \label{eq:jev_decision}
\end{equation}
where $\theta$ denotes the parameters of the backbone and the decision head.
For a labeled decision request $x$, let $\mathbf{y}=(y_1,\ldots,y_K)$ denote the target distribution over its candidates, as determined by the annotation. When there is a single correct choice, $\mathbf{y}$ assigns probability one to that candidate and zero to the others. We train the model by minimizing the cross-entropy between this target distribution and the predicted candidate distribution,
\begin{equation}
    \mathcal{L}_{\mathrm{SFT}}(\theta;x,\mathbf{y})
    = -\sum_{k=1}^{K} y_k \log \pi_\theta(a_k \mid x).
    \label{eq:jev_supervised_loss}
\end{equation}

\subsection{Agent Interaction and Adaptation}
\label{sec:agent_adaptation}

\paragraph{Agent interaction.}
When the agent needs to choose its next action, the harness combines the task instruction, current observation, and interaction history to form the state in the decision request. It then formulates a question about the next action and provides a corresponding list of candidates based on the environment's action interface. Given this request, the decision model scores all candidates in a single forward pass and selects an option according to the policy in Eq.~\eqref{eq:jev_decision}. The selected option may specify a complete action or one of its components. For example, once a command has been selected, the harness can use that command to construct a follow-up request asking which object it should act on. Once the action is fully specified, the harness executes it and records both the action and the resulting observation in the interaction history for subsequent decisions.

\paragraph{Supervised adaptation.}
To develop general decision-making ability, we train the model on decision requests constructed from text and multimodal tasks. Binary judgments use the two truth values as candidates, multiple-choice questions use the provided answer options, and discrete scoring tasks use the possible score values. Each example's annotation determines the target distribution $\mathbf{y}$ over its candidates. Minimizing the loss in Eq.~\eqref{eq:jev_supervised_loss} on these examples yields \textbf{Jev-Base}.
For agent tasks, we adapt Jev-Base to select actions based on the current observation and interaction history. Training data comprise human demonstrations and trajectories collected with programmatic experts or external teacher models. The data sources and selection criteria for each environment are described in the experimental setup. We convert these demonstrations into labeled decision requests using the same interface as during interaction. Each request $x$ is reconstructed from the information available at the corresponding decision. The demonstration annotation is mapped to the candidate list to obtain the target distribution $\mathbf{y}$. For each agent setting, Jev-Base is fine-tuned on the resulting $(x,\mathbf{y})$ pairs using Eq.~\eqref{eq:jev_supervised_loss}. The resulting \textbf{JevAgent-SFT} policy serves as the initialization for reinforcement learning.

\subsection{Reinforcement Learning over Decisions}
\label{sec:rl}

Starting from JevAgent-SFT, we train the policy using the outcomes of its own interactions. The agent collects complete episodes through the harness and receives a reward at the end of each episode. We use these rewards to optimize the policy over candidate choices and reduce the cost of each update by sampling which decisions to include.

\paragraph{Decision-level policy optimization.}
An autoregressive policy generates an action by sampling one token at a time from the vocabulary, conditioned on the input and the tokens generated so far. In GRPO~\cite{shao2024deepseekmath}, each generated token contributes a separate policy ratio. Given a decision request $x$, JevAgent scores all candidates in $\mathcal{A}$ in a single forward pass. During rollout, we sample a candidate $a \sim \pi_{\mathrm{old}}(\cdot \mid x)$ from the candidate distribution predicted by the behavior policy (Eq.~\eqref{eq:jev_decision}). At update time, we compute the policy ratio for this choice as
\begin{equation}
r(\theta)
= \frac{\pi_\theta(a \mid x)}
       {\pi_{\mathrm{old}}(a \mid x)}.
\label{eq:decision_ratio}
\end{equation}
When an environment action requires several choices, the harness constructs a separate request for each choice and includes the preceding selections in its context. For example, after the policy selects a command type, the next request specifies that type and asks which object the command should act on. Each choice therefore contributes one ratio computed from its own request.

Using this sampling rule, we collect $G$ episodes from each initial state. Following GRPO, we standardize the episode rewards within each group to obtain an advantage $A_i$ shared by all choices in episode $i$. For each choice, we use the ratio in Eq.~\eqref{eq:decision_ratio} to compute the clipped policy loss~\cite{schulman2017proximal},
\begin{equation}
\ell(\theta)
= -\min\!\left(
    r(\theta) A_i,\,
    \operatorname{clip}\bigl(r(\theta),1-\epsilon,1+\epsilon\bigr) A_i
  \right),
\end{equation}
where $\epsilon$ is the clipping range. Let $\ell_{i,t}(\theta)$ denote the mean loss of the choices that form the $t$-th environment action in episode $i$. We average over the $T_i$ actions in each episode and give all $G$ episodes equal weight in the group objective,
\begin{equation}
\mathcal{L}(\theta)
= \frac{1}{G}\sum_{i=1}^{G}
  \frac{1}{T_i}\sum_{t=1}^{T_i}\ell_{i,t}(\theta).
\label{eq:rl_objective}
\end{equation}

\paragraph{Importance-sampled updates.}
To reduce policy update cost on long trajectories, we subsample environment actions using importance scores computed from rollout statistics. Let $q=\pi_{\mathrm{old}}(a\mid x)$ denote the behavior-policy probability of a selected candidate. For a softmax decision head, the derivative of the candidate's log probability with respect to its own logit is $1-q$. We use $\lvert A_i\rvert(1-q)$ as a proxy for update importance. Averaging this proxy over the choices within each action and incorporating the weight $1/T_i$ from Eq.~\eqref{eq:rl_objective} gives
\begin{equation}
    s_{i,t}
    = \frac{\lvert A_i\rvert}{T_i}\bigl(1-\bar q_{i,t}\bigr),
    \label{eq:importance}
\end{equation}
where $\bar q_{i,t}$ is the mean behavior-policy probability of the choices that form action $t$ in trajectory $i$. Computing this score requires no additional model evaluations.

We exclude trajectories with zero advantage and assign the remaining actions inclusion probabilities $p_{i,t}$ based on their importance scores. Actions with higher scores receive greater sampling priority, and the probabilities are scaled to target an expected retention ratio $\rho$ across the rollout batch. We sample actions independently and retain all choices belonging to each selected action.
To correct for unequal inclusion probabilities, we weight each retained action's loss by $1/p_{i,t}$~\cite{horvitz1952generalization}. The resulting estimator of the objective in Eq.~\eqref{eq:rl_objective} is
\begin{equation}
    \widehat{\mathcal{L}}_{\mathrm{IS}}(\theta)
    = \frac{1}{G}\sum_{i=1}^{G}\frac{1}{T_i}
      \sum_{t:\,(i,t)\,\text{retained}}
      \frac{\ell_{i,t}(\theta)}{p_{i,t}}.
    \label{eq:sampled_rl_objective}
\end{equation}
Here, $G$ and $T_i$ retain their values before sampling. For the collected trajectories, inverse-probability weighting yields an unbiased estimate of the gradient of Eq.~\eqref{eq:rl_objective}, provided that inclusion probabilities are held fixed and are positive for all nonzero loss terms.
\section{Experiments}

\begin{table*}[t]
\centering
\caption{\textbf{Results on BALROG}~\cite{paglieri2025balrog}.
We report mean normalized progress (\%, $\uparrow$).
General-purpose baseline results are from the BALROG paper~\cite{paglieri2025balrog} and its leaderboard~\cite{balrogLeaderboard2026}.
JevAgent uses image--text observations except in TextWorld, which is text-only.
Each column highlights the \textbf{best} and \underline{second-best} scores.
}
\label{tab:balrog_main}
\small
\setlength{\tabcolsep}{4pt}
\renewcommand{\arraystretch}{1.08}
\begin{tabular}{llcccccc}
\toprule
Method & Backbone & BabyAI & Baba Is AI & MiniHack & TextWorld & Crafter & NetHack \\
\midrule
\multicolumn{8}{l}{\textbf{\textit{General-purpose LLM agents (text only)}}} \\
\multirow{2}{*}{CoT prompting}
 & DeepSeek-R1-Distill-Qwen-32B & 48.00 & 40.00 & 2.50 & 10.59 & 15.00 & 0.74 \\
 & DeepSeek-R1 & 74.00 & 50.83 & 25.00 & 21.76 & 36.36 & 1.40 \\
\addlinespace[2pt]
\multirow{7}{*}{BALROG prompting}
 & GPT-4o & 77.60 & 33.66 & 10.00 & 39.31 & 33.10 & 0.37 \\
 & Gemini-2.5-Pro-Exp & 80.00 & 56.67 & 17.50 & 49.22 & 55.00 & 1.70 \\
 & Gemini-3-Pro & 96.00 & 88.33 & 40.00 & 60.20 & 57.27 & 6.77 \\
 & Gemini-3.1-Pro-Thinking & \underline{98.00} & 83.33 & 27.50 & 75.69 & 55.00 & 2.60 \\
 & GPT-5.6-Sol-Max & \underline{98.00} & 96.67 & 42.50 & 63.53 & 55.91 & 3.22 \\
 & Claude-Opus-5-Max & \textbf{100.00} & 95.83 & 37.50 & 71.57 & 68.18 & \underline{7.30} \\
 & GPT-6-Astra-Max & \textbf{100.00} & \textbf{100.00} & \textbf{65.00} & 54.51 & \underline{76.82} & \textbf{13.24} \\
\midrule
\multicolumn{8}{l}{\textbf{\textit{General-purpose VLM agents (image + text)}}} \\
\multirow{4}{*}{BALROG prompting}
 & GPT-4o & 62.00 & 18.62 & 5.00 & -- & 26.81 & 0.37 \\
 & Gemini-2.5-Pro-Exp & 74.00 & 53.33 & 12.50 & -- & 37.30 & 1.60 \\
 & Claude-3.5-Sonnet & 82.00 & 34.50 & 22.50 & -- & 37.30 & 1.20 \\
 & Qwen2-VL-72B-Instruct & 34.00 & 5.90 & 2.50 & -- & 18.60 & 0.00 \\
\midrule
\multicolumn{8}{l}{\textbf{\textit{Task-adapted agents}}} \\
TAME~\cite{pasiekatame} & Gemini-2.5-Pro & 92.00 & 67.50 & 18.33 & 52.73 & 55.00 & 1.70 \\
HSI~\cite{zhou2026hierarchical} & DeepSeek-V4-Flash & 81.30 & -- & 15.80 & 65.00 & 44.60 & 0.20 \\
AutoMem~\cite{wu2026automem} & Qwen2.5-32B-Instruct & -- & -- & 30.00 & -- & 51.36 & 1.85 \\
\midrule
\multicolumn{8}{l}{\textbf{\textit{Decision-model agents (ours)}}} \\
\rowcolor{jevgray}
Jev-Base & Qwen3.8-27B & 64.80 & 42.00 & 17.50 & 46.08 & 34.09 & 0.00 \\
\rowcolor{jevgray}
JevAgent-SFT & Qwen3.8-27B & \textbf{100.00} & 97.50 & \underline{62.50} & \underline{79.41} & 59.55 & 1.32 \\
\rowcolor{jevgray}
JevAgent-RL & Qwen3.8-27B & -- & \underline{99.00} & \textbf{65.00} & \textbf{84.41} & \textbf{78.64} & 1.69 \\
\bottomrule
\end{tabular}
\end{table*}

\begin{table}[t]
\centering
\caption{\textbf{Results on AndroidControl and \mbox{AndroidWorld}}~\cite{li2024effects,rawles2025androidworld}.
AC-High reports step accuracy (\%) under high-level instructions.
OOD is the unweighted mean over the unseen-app, unseen-task, unseen-category splits.
AW reports task success rates (\%).}
\label{tab:mobile_main}
\scriptsize
\setlength{\tabcolsep}{2.0pt}
\renewcommand{\arraystretch}{1.09}
\providecolor{jevgray}{gray}{0.93}
\resizebox{\columnwidth}{!}{%
\begin{tabular}{llccc}
\toprule
\multirow{2}{*}{Method} & \multirow{2}{*}{Backbone}
& \multicolumn{2}{c}{AC-High} & \multicolumn{1}{c@{}}{AW} \\
\cmidrule(lr){3-4}\cmidrule(l){5-5}
& & Overall & OOD & Score \\
\midrule
\multicolumn{5}{@{}l}{\textbf{\textit{Prompted agents}}} \\
M3A (tree)~\cite{rawles2025androidworld} & GPT-4 Turbo & -- & -- & 30.60 \\
M3A~\cite{rawles2025androidworld} & GPT-4o & -- & 60.17 & 36.60 \\
T3A~\cite{rawles2025androidworld} & GPT-4o & -- & 55.50 & 41.90 \\
\midrule
\multicolumn{5}{@{}l}{\textbf{\textit{GUI-trained generative agents}}} \\
AppVLM-base~\cite{papoudakis2025appvlm} & PaliGemma-3B-896 & -- & 65.47 & 11.40 \\
AppVLM~\cite{papoudakis2025appvlm} & PaliGemma-3B-896 & -- & 62.27 & 37.80 \\
ASL~\cite{tang2026beyond} & Qwen2.5-7B-Instruct & -- & 61.77 & 46.30 \\
UI-TARS~\cite{qin2025ui} & Qwen2-VL-72B & 74.70 & -- & 46.60 \\
GUI-Owl~\cite{ye2025mobile} & Qwen2.5-VL-7B-Instruct & 72.80 & -- & 66.40 \\
UI-Venus-Navi~\cite{gu2025ui} & Qwen2.5-VL-72B & 77.20 & -- & 65.90 \\
MAI-UI~\cite{zhou2025mai} & Qwen3-VL-32B & 75.50 & -- & 73.30 \\
MobileRL (SFT)~\cite{xu2026mobilerl} & GLM-4.1V-9B-Base & 77.50 & -- & 66.20 \\
MobileRL (+RL)~\cite{xu2026mobilerl} & GLM-4.1V-9B-Base & 73.90 & -- & \underline{80.20} \\
\midrule
\multicolumn{5}{@{}l}{\textbf{\textit{Candidate-action agents}}} \\
V-Droid~\cite{dai2026v} & Llama-3.1-8B-Instruct & -- & -- & 59.50 \\
Jev-Mobile~\cite{zhang2026jev} & Qwen3.8-Max + Jev & -- & -- & 79.00 \\
\midrule
\multicolumn{5}{@{}l}{\textbf{\textit{JevAgent (ours)}}} \\
\rowcolor{jevgray}
Jev-Base & Qwen3.8-27B & 69.53 & 68.37 & 62.07 \\
\rowcolor{jevgray}
JevAgent-SFT & Qwen3.8-27B & \textbf{77.75} & \textbf{76.94} & 69.83  \\
\rowcolor{jevgray}
JevAgent-RL & Qwen3.8-27B & \underline{77.58} & \underline{76.63} & \textbf{82.76} \\
\bottomrule
\end{tabular}%
}
\end{table}

\begin{table}[t]
\centering
\caption{\textbf{Results on Decision Index Public}~\cite{decisionindex2026}.
All four models have 27B parameters.
We report accuracy (\%) for each vision benchmark and chance-corrected scores for each text capability area.
\textbf{Overall} denotes the weighted index for each modality.
}
\label{tab:decision_index_public}
\footnotesize
\setlength{\tabcolsep}{2pt}
\renewcommand{\arraystretch}{1.08}
\begin{tabular*}{\columnwidth}{@{\extracolsep{\fill}}lcccc@{}}
\toprule
\multirow{2}{*}{Benchmark}
  & \multicolumn{2}{c}{Generative models}
  & \multicolumn{2}{c}{Decision models} \\
\cmidrule(lr){2-3}\cmidrule(l){4-5}
  & Qwen3.8 & Qwen3.8-SFT & PPLX-v1.1 & Jev-Base \\
\midrule
\multicolumn{5}{@{}l}{\textbf{\textit{Vision Public}}} \\
CV-Bench          & 84.45 & \textbf{88.62}    & 85.03             & \underline{88.42} \\
BLINK             & 74.30 & \underline{84.08} & 73.57             & \textbf{85.64}    \\
RealWorldQA       & 78.95 & 81.15             & \underline{82.68} & \textbf{82.85}    \\
CharXiv           & 79.14 & 79.70             & \textbf{85.15}    & \underline{83.27} \\
InfographicVQA    & 95.49 & \underline{98.77} & \textbf{99.18}    & 98.36             \\
Mind2Web          & 83.76 & 87.15             & \underline{87.98} & \textbf{90.75}    \\
Winoground        & 90.88 & 92.00             & \underline{93.25} & \textbf{93.75}    \\
KIE: CORD + FUNSD & 94.65 & \underline{95.82} & 95.50             & \textbf{95.94}    \\
Hateful Memes     & 66.12 & \underline{73.62} & 71.39             & \textbf{76.09}    \\
R-Bench-M         & 30.23 & 39.10             & \underline{41.35} & \textbf{43.61}    \\
MMMU-Pro vision   & 43.58 & 51.04             & \underline{51.91} & \textbf{54.28}    \\
\rowcolor{jevgray}
\textbf{Overall}  & 68.39 & \underline{74.74} & 73.54             & \textbf{77.42}    \\
\midrule
\multicolumn{5}{@{}l}{\textbf{\textit{Text Public}}} \\
Knowledge \& Reasoning      & 32.44 & \underline{53.45} & 52.11 & \textbf{57.88} \\
Language Understanding      & 47.40 & \underline{70.86} & 67.57 & \textbf{71.63} \\
Retrieval \& Classification & 57.83 & \underline{68.74} & 61.23 & \textbf{69.62} \\
Tools \& Automation         & 72.80 & \underline{83.33} & 78.86 & \textbf{84.48} \\
Arts \& Human Taste         & 34.91 & \underline{48.92} & 47.18 & \textbf{52.16} \\
\rowcolor{jevgray}
\textbf{Overall}            & 49.02 & \underline{66.02} & 62.33 & \textbf{68.08} \\
\bottomrule
\end{tabular*}
\end{table}

\subsection{Experimental Setup}
\label{sec:setup}

\paragraph{Benchmarks and Metrics.}
We evaluate general decision capabilities on the public Text and Vision suites of Decision Index v0.3~\cite{decisionindex2026}, reporting accuracy on 11 vision benchmarks, chance-corrected scores for five text capability areas, and a weighted overall score for each modality. For generative baselines, we apply softmax to the logits of tokens corresponding to the option labels to obtain option probabilities, and select the most probable option as the predicted answer. We further evaluate JevAgent on interactive games and mobile GUI control. For games, we report mean normalized progress (\%) over 440 episodes across the six BALROG environments~\cite{paglieri2025balrog}. For mobile GUI control, we evaluate offline action prediction under AndroidControl's high-level instruction setting~\cite{li2024effects}, reporting overall step accuracy on 8,444 unique test steps pooled across four splits, alongside the OOD score. On AndroidWorld~\cite{rawles2025androidworld}, we assess online task completion through sequential interaction and report the task success rate across 116 task types.

\paragraph{Agent Harness.}
JevAgent's harness constructs context and candidate actions tailored to each interactive environment.
In games, each decision request includes the game and subtask names, task description, current observation, recent interaction history, and candidate actions. The observation window spans up to 16 steps, with only textual information and executed actions retained in the history. TextWorld uses text-only input, while the other environments additionally include a single image of the current game screen. 
For mobile GUI control, the model uses a shared input format comprising the task instruction, current screenshot, structured information about visible UI elements, and action history. The harness constructs candidate operations from the current screen, specifying target elements for clicks and long presses. A generative model used without additional fine-tuning supplies open-ended arguments such as input text and app names. AndroidControl uses recorded demonstration actions as history, whereas AndroidWorld records actions executed during online interaction along with their arguments.

\paragraph{Supervision Sources.}

To build a general decision model, we collect examples from public text and vision datasets and convert them into a unified decision format, using class labels, answers, or rating levels as candidate options and deriving supervision from the original annotations. Text tasks cover natural language inference, reading comprehension, and classification. Vision tasks include object recognition and counting, spatial relation judgments and cross-image correspondence, chart and document understanding, diagram reasoning, and web element selection. We also incorporate the decision data released with PPLX Decider v1.1~\cite{pplx_decider}. The resulting general decision training set contains 1.64M text examples and 192K vision examples.

To support agent adaptation, we further collect demonstrations for interactive games and mobile GUI control. In BALROG~\cite{paglieri2025balrog}, we collect complete interaction trajectories using programmatic experts based on rules or search, or the LLM GPT-6.1-Sol~\cite{openai2026gpt61sol}. 
We retain successful trajectories for tasks that can be solved to completion. For long-horizon exploration or open-ended tasks, we prioritize demonstrations that advance further, as measured by milestone attainment, achievement counts, and game progress. We then sample for coverage across subtasks and remove duplicate inputs, yielding 480K decision examples. 
For mobile GUI control, we sample 74K examples with only high-level instructions and 27K with step-level instructions from the human demonstrations in AndroidControl~\cite{li2024effects}. We also use GPT-6.1-Sol to collect teacher demonstrations in AndroidWorld~\cite{rawles2025androidworld}, yielding 12K decision examples. The combined GUI dataset contains 114K examples.

\paragraph{Training Details.}
The decision model uses the pretrained Qwen3.8-27B model as its backbone. Its linear decision head supports 255 candidates and is initialized from the rows of the vocabulary prediction head corresponding to the option tokens. The visual encoder remains frozen throughout supervised fine-tuning. Training on general decision data for one epoch yields Jev-Base, which is then fine-tuned separately on demonstrations for games and mobile GUI control. Both runs use a learning rate of $2\times10^{-6}$ and a global batch size of 512 for one epoch.

RL collects interaction trajectories and uses importance sampling for policy updates, with a target retention ratio of $\rho=0.25$.
Training and test sets use disjoint maps, task instances, or initialization seeds, depending on the environment.
For games, Baba Is AI assigns binary rewards based on task completion, while MiniHack and TextWorld use terminal normalized progress scores. Crafter uses the fraction of all achievements unlocked per episode, and NetHack rewards are based on native game scores. Game training uses a group size of 8, with a batch size of 8 for Crafter and 16 for the other games. 
Results  are reported after 50 policy updates.
For mobile GUI control, each batch contains 16 task instances, with a group size of 16. Rewards use the environment's terminal scores. Following MobileRL~\cite{xu2026mobilerl}, we replay trajectories in which the model achieves full scores on difficult tasks during policy updates. Training and latency tests use NVIDIA A800 (80GB) GPUs.

\subsection{Main Results}
\label{sec:main_results}

\paragraph{General Decision Tasks.}
As shown in Table~\ref{tab:decision_index_public}, Jev-Base achieves the highest overall scores on Text (68.08) and Vision (77.42) among the four 27B models, ranking first in all five text capability areas and on eight of the eleven vision benchmarks. Its gains on Text and Vision are 19.06 and 9.03 points over the pretrained Qwen3.8 backbone, and 5.75 and 3.88 points over the decision model PPLX-v1.1. To examine the effect of the modeling approach, we compare Jev-Base with Qwen3.8-SFT using the same backbone and training data. 
During training, Jev-Base directly fits the target distribution over candidate options, while Qwen3.8-SFT minimizes cross-entropy over the full vocabulary using the answer token for the correct option as its target. Jev-Base outperforms this generative counterpart by 2.06 points on Text and 2.68 points on Vision. It improves on Tools \& Automation (+1.15 points) and image--text matching (Winoground, +1.75 points), with particularly pronounced gains in Knowledge \& Reasoning (+4.43 points) and web action selection (Mind2Web, +3.60 points).

\paragraph{Interactive Games.}
As shown in Table~\ref{tab:balrog_main}, supervised adaptation on expert trajectories improves Jev-Base across all six games, with the largest gains on Baba Is AI (+55.50) and MiniHack (+45.00). Tasks in both environments take on the order of a hundred turns to complete, and expert trajectories provide step-by-step supervision for actions such as changing rules in Baba Is AI and using items in MiniHack~\cite{paglieri2025balrog}. On BabyAI, JevAgent-SFT already achieves the maximum score of 100.00, so we report no separate RL result. Decision-level RL further raises the TextWorld score to 84.41 (+5.00). On MiniHack, JevAgent-RL ties GPT-6-Astra-Max for first place at 65.00, ahead of AutoMem (30.00), the strongest task-adapted baseline in this environment. RL yields its largest gain on Crafter, where progress is measured by the number of achievements unlocked. JevAgent-RL reaches 78.64 (+19.09), surpassing the strongest external baseline, GPT-6-Astra-Max (76.82). On NetHack, JevAgent-RL scores 1.69, above Gemini-2.5-Pro-Exp (1.60) and Claude-3.5-Sonnet (1.20) with image--text observations, though overall progress remains limited. Completing NetHack typically requires $10^4$--$10^5$ turns, and the progress score depends on the dungeon depth or experience level reached~\cite{paglieri2025balrog}. Reaching a new milestone can therefore require sustained exploration, and episode-level feedback alone makes it difficult to identify which earlier decisions contributed to that progress.

\paragraph{Mobile GUI Control.}
As shown in Table~\ref{tab:mobile_main}, JevAgent-SFT achieves overall and OOD accuracies of 77.75\% and 76.94\% on AndroidControl, improving over Jev-Base by 8.22 and 8.57 percentage points, respectively. On AndroidWorld, supervised adaptation increases task success from 62.07\% to 69.83\%, and decision-level RL further raises it to 82.76\% (+12.93 percentage points) while largely preserving AndroidControl accuracy. These results show that supervised adaptation improves single-step action selection, while decision-level RL strengthens sequential decision-making toward overall task goals. JevAgent-RL also achieves a higher task success rate than MobileRL (80.20\%), an RL-trained generative GUI agent, and Jev-Mobile (79.00\%), which uses a VLM to plan local goals and Jev for action execution. These comparisons demonstrate the competitiveness of direct decision policies optimized for episode-level objectives in mobile GUI tasks.

\begin{table}[t]
\centering
\caption{\textbf{Decision efficiency and task performance.} Both agents use the Qwen3.8-27B backbone. Progress is mean normalized game progress; Dec./ep.\ is the mean number of decisions per episode. Output length and latency are averaged per decision. The generative agent's output length includes all reasoning and answer tokens; JevAgent selects one option, counted as 1.}
\label{tab:generative_decision_agents}
\small
\setlength{\tabcolsep}{3pt}
\renewcommand{\arraystretch}{1.08}
\resizebox{\columnwidth}{!}{%
\begin{tabular}{lcccc}
\toprule
Agent & Progress (\%) $\uparrow$ & Dec./ep. & Output length $\downarrow$ & Latency (s) $\downarrow$ \\
\midrule
\multicolumn{5}{@{}l}{\textbf{\textit{Crafter}}} \\
Generative agent & 55.00 & 339.30 & 35.68 & 3.12  \\
\rowcolor{jevgray}
JevAgent         & 78.64 & 294.30 & 1.00     & 0.69  \\
\midrule
\multicolumn{5}{@{}l}{\textbf{\textit{TextWorld}}} \\
Generative agent & 80.20 & 84.80 & 27.78 & 2.19 \\
\rowcolor{jevgray}
JevAgent         & 84.41 & 91.03 & 1.00     & 0.55 \\
\bottomrule
\end{tabular}%
}
\end{table}

\subsection{Decision Efficiency and Task Performance}
\label{sec:generative_comparison}

To compare task performance and decision efficiency, we fine-tune both agents from the same Qwen3.8-27B backbone, first on the same general decision data and then on the same expert trajectories. Both agents use the same interface for observations, interaction history, and candidate actions: JevAgent learns to predict candidate probabilities, while the generative agent learns to generate option text. Both agents then undergo RL separately on Crafter and TextWorld. JevAgent uses decision-level GRPO with importance-sampled updates at $\rho=0.25$, while the generative agent uses standard GRPO. After warm-up, latency is measured on the same NVIDIA A800 (80GB) GPU with a batch size of 1, from model-ready input to action selection.

As shown in Table~\ref{tab:generative_decision_agents}, JevAgent achieves higher  progress and lower per-decision latency in both environments. On Crafter, mean progress increases from 55.00\% to 78.64\%, while decision latency decreases from 3.12\,s to 0.69\,s, yielding a $4.52\times$ speedup. On TextWorld, mean progress improves by 4.21 percentage points, and decision latency decreases from 2.19\,s to 0.55\,s, yielding a $3.98\times$ speedup. The generative agent produces reasoning and answer text at each decision, whereas JevAgent predicts candidate action probabilities in a single forward pass, avoiding token-by-token generation overhead. These results show that candidate-selection policies trained through supervised adaptation and RL can make faster decisions while effectively supporting sustained interaction toward overall task goals.

\begin{table}[t]
\centering
\caption{\textbf{Effect of action sampling on RL.} $\rho$ denotes the target action retention ratio, expressed as a percentage. Costs are cumulative A800 GPU-hours; Total includes rollouts and policy updates.}
\label{tab:rl_sampling_cost}
\small
\setlength{\tabcolsep}{3pt}
\renewcommand{\arraystretch}{1.08}
\resizebox{\columnwidth}{!}{%
\begin{tabular}{lcccc}
\toprule
\multirow{2}{*}{Strategy}
& \multirow{2}{*}{$\rho$ (\%)}
& \multirow{2}{*}{Progress (\%) $\uparrow$}
& \multicolumn{2}{c}{Cost (GPU-hours) $\downarrow$} \\
\cmidrule(lr){4-5}
& & & Update & Total \\
\midrule
\multicolumn{5}{@{}l}{\textbf{\textit{Crafter}}} \\
Full update         & 100  & 75.45    & 495.13 & 655.07 \\
Importance sampling & 50   & 74.55 & 241.89 & 402.31 \\
\rowcolor{jevgray}
Importance sampling & 25   & 74.09 & 117.09 & 267.25 \\
Importance sampling & 12.5 & 70.00 & 64.77  & 216.74 \\
Random sampling     & 25   & 69.09 & 120.85 & 277.84 \\
\midrule
\multicolumn{5}{@{}l}{\textbf{\textit{TextWorld}}} \\
Full update         & 100  & 81.67 & 106.03 & 131.66 \\
Importance sampling & 50   & 80.59 & 49.25  & 74.65  \\
\rowcolor{jevgray}
Importance sampling & 25   & 81.08 & 23.48  & 48.52  \\
Importance sampling & 12.5 & 77.65 & 12.69  & 38.23  \\
Random sampling     & 25   & 64.80 & 24.49  & 50.70  \\
\bottomrule
\end{tabular}%
}
\end{table}

\subsection{Ablation Studies}
\label{sec:ablation}

To limit cost, we run ablations on Crafter and TextWorld with a reduced batch size of 4, training each variant for 50 policy updates on 16 A800 GPUs. Table~\ref{tab:rl_sampling_cost} reports mean normalized progress and cumulative GPU-hours for updates alone and rollouts plus updates.

\paragraph{Effect of sampling strategy.}
At $\rho=25\%$, importance sampling achieves higher progress than random sampling by 5.00 percentage points on Crafter and 16.28 points on TextWorld, with comparable update costs. Relative to full updates, it reduces update costs by 76.4\% and 77.9\%, while progress decreases by only 1.36 and 0.59 points, respectively. Including rollout costs, total costs decrease by 59.2\% and 63.1\%. These results show that importance sampling substantially reduces RL cost while maintaining progress close to full updates.

\paragraph{Effect of retention ratio.}
Reducing $\rho$ from $50\%$ to $25\%$ halves the update cost in both environments, while progress changes only slightly: it decreases by 0.46 on Crafter and increases by 0.49 on TextWorld. Further reducing $\rho$ to $12.5\%$ saves additional computation but lowers progress by 4.09 and 3.43 points, respectively, relative to $\rho=25\%$. Across the tested ratios, $\rho=25\%$ offers a favorable trade-off between performance and efficiency, substantially reducing computational cost while maintaining progress close to that of full updates.
\section{Conclusion}
\label{sec:conclusion}

We present JevAgent, a complete agent system for sustained interaction, built around a decision model for action selection and a harness for execution, feedback processing, and context updates. 
Its training spans general decision learning, task-specific adaptation, and decision-level RL, progressively improving single-step action selection and sequential decision-making toward task goals.
Experiments show state-of-the-art performance on multiple game and mobile GUI tasks, with single-pass candidate probability prediction reducing decision latency and importance sampling lowering update costs.
However, JevAgent still relies on environment-specific candidates and faces challenges in very long-horizon exploration. Future work could explore decision learning in open-ended action spaces, jointly optimize action selection and free-form argument generation, and improve long-horizon credit assignment to support complex coding and office automation tasks.

{
    \small
    \bibliographystyle{ieeenat_fullname}
    \bibliography{main}
}

\clearpage
\appendix
\clearpage

\section{Agent Harness Details}
\label{sec:supp-harness}

For games other than TextWorld, the harness enumerates the named actions exposed by the environment wrapper and maps the selected candidate to its native action identifier or key command. In TextWorld, Coin Collector uses complete commands as candidates, while Treasure Hunter and The Cooking Game construct commands through successive choices of a command form and its required direction or objects. A command requiring two objects involves three decisions, with each subsequent choice conditioned on the preceding selections. Object candidates come from a vocabulary of up to 124 names extracted from observed text. The harness assembles the selected components into a complete command and submits it as a single environment action.

For mobile GUI control, click and long-press candidates specify the operation, target name, and pixel bounds. In AndroidControl~\cite{li2024effects}, candidate construction prioritizes explicitly actionable UI elements, supplemented by eligible descendant elements and other visible targets. The menu contains at most 246 click and long-press candidates and nine general operations covering scrolling in four directions, home navigation, back navigation, waiting, opening an app, and entering text. AndroidWorld~\cite{rawles2025androidworld} uses an environment-specific action menu that may also include \texttt{Answer} and \texttt{Finish}. For coordinate-based operations, candidates with the same operation type and execution point are deduplicated. Clicks and long presses execute at the center of the selected target's bounds.

\section{Training Data Construction}
\label{sec:supp-training-data}

\subsection{General Decision Data}
\label{sec:supp-general-data}

We combine PPLX v1.1~\cite{pplx_decider} data with additional text and visual examples, yielding 1,830,443 samples covering binary verification, multiple-choice selection, and discrete scoring. Table~\ref{tab:supp-general-data} summarizes the counts by modality and decision type, while Table~\ref{tab:supp-data-sources} provides the breakdown by source.

\paragraph{Text data.}
We construct additional text data through public data conversion, programmatic synthesis, and language model generation. For ANLI~\cite{nie2020anli}, the premise and hypothesis form the context, and the original label supervises selection among entailment, contradiction, and neutrality. Directly converted GPQA~\cite{rein2024gpqa} and MMLU-Pro~\cite{wang2024mmlupro} examples retain their original questions, options, and answers. Programmatic examples derive labels from executable rules or exact computations. Language models generate task variants, including pairs in which changing a key fact alters the correct choice. Selected generated subsets undergo independent verification with the intended labels hidden, checking label consistency, ambiguity, and answer leakage.

Records containing multiple questions are split into individual samples sharing the same context. Binary judgments use the ordered candidates \texttt{false} and \texttt{true}, while discrete-scoring tasks retain their original score levels. Hard labels become one-hot targets, and existing soft targets are retained when no hard label is supplied. Candidate shuffling applies the same permutation to the target distribution. We exclude samples without usable supervision and those exceeding 8,192 input tokens after formatting and tokenization with the training pipeline.

\begin{table}[t]
\centering
\small
\setlength{\tabcolsep}{3pt}
\caption{General decision training samples by modality and type.}
\label{tab:supp-general-data}
\begin{tabular}{lrrrr}
\toprule
Modality & Binary & Choice & Score & Total \\
\midrule
Text
& 213,932 & 1,372,195 & 51,909 & 1,638,036 \\
Visual
& 97,690 & 84,716 & 10,001 & 192,407 \\
\midrule
\textbf{Total}
& \textbf{311,622} & \textbf{1,456,911}
& \textbf{61,910} & \textbf{1,830,443} \\
\bottomrule
\end{tabular}
\end{table}

\begin{table*}[t]
\centering
\footnotesize
\setlength{\tabcolsep}{2pt}
\renewcommand{\arraystretch}{1.0}
\caption{Training samples by source and modality. Counts include converted and synthetic examples associated with the listed sources or task families.}
\label{tab:supp-data-sources}
\begin{tabular}{lrlrlrlr}
\toprule
\multicolumn{4}{c}{\textbf{Text data}} &
\multicolumn{4}{c}{\textbf{Visual data}} \\
\cmidrule(lr){1-4}\cmidrule(lr){5-8}
Source & Samples & Source & Samples &
Source & Samples & Source & Samples \\
\midrule
PPLX v1.1~\cite{pplx_decider} & 625,547 &
Habermas Machine~\cite{tessler2024habermas} & 167 &
PPLX v1.1~\cite{pplx_decider} & 1,000 &
InfographicVQA~\cite{mathew2022infographicvqa} & 7,925 \\

ACOS~\cite{cai2021acos} & 179,121 &
HellaSwag~\cite{zellers2019hellaswag} & 18,281 &
ADE20K~\cite{zhou2019ade20k} & 3,884 &
Mind2Web~\cite{deng2023mind2web} & 7,350 \\

Amazon ESCI~\cite{reddy2022esci} & 76,294 &
HLE~\cite{hle2026benchmark} & 2 &
AI2D~\cite{kembhavi2016ai2d} & 3,194 &
NLVR2~\cite{suhr2019nlvr2} & 7,342 \\

ANLI~\cite{nie2020anli} & 16,686 &
Home Appliance~\cite{decisionindex2026} & 8,530 &
BDD100K~\cite{yu2020bdd100k} & 1,207 &
Omni3D-SUNRGBD~\cite{brazil2023omni3d,song2015sunrgbd} & 1,060 \\

API-Bank~\cite{li2023apibank} & 15,543 &
HoVer~\cite{jiang2020hover} & 33,416 &
BLINK~\cite{fu2025blink} & 940 &
PlotQA~\cite{methani2020plotqa} & 9,016 \\

BANKING77~\cite{casanueva2020banking77} & 15,991 &
iSarcasmEval~\cite{abu2022isarcasmeval} & 21,038 &
ChartQA~\cite{masry2022chartqa} & 594 &
PrideMM~\cite{shah2024memeclip} & 3,258 \\

BBH~\cite{suzgun2023bbh} & 40,194 &
Jev-Decisions~\cite{jev_decisions_v1} & 19,958 &
CharXiv~\cite{wang2024charxiv} & 2,427 &
RealWorldQA~\cite{xai2024realworldqa} & 276 \\

BEV~\cite{bev_decision} & 70,426 &
MMLU-Pro~\cite{wang2024mmlupro} & 38,380 &
COCO~\cite{lin2014coco} & 7,108 &
RefCOCO~\cite{yu2016refcoco} & 5,540 \\

BFCL~\cite{patil2025bfcl} & 18,307 &
MuSR~\cite{sprague2024musr} & 15,365 &
CORD~\cite{park2019cord} & 2,545 &
RefCOCOg~\cite{mao2016refcocog} & 5,662 \\

BPoMP~\cite{abdibayev2021bpomp} & 1,440 &
New Yorker~\cite{hessel2023newyorker} & 22,212 &
CV-Bench~\cite{tong2024cambrian} & 600 &
SAT~\cite{ray2025sat} & 30,501 \\

BRIGHT~\cite{su2025bright} & 2,621 &
NLI4CT~\cite{jullien2023nli4ct} & 18,823 &
FigureQA~\cite{kahou2018figureqa} & 6,692 &
ScienceQA~\cite{lu2022scienceqa} & 1,236 \\

cfcolor~\cite{odonovan2014cfcolor} & 1 &
PhishNChips~\cite{phishnchips2026} & 26,138 &
FunKPoint~\cite{lai2021functional} & 489 &
SPair-71k~\cite{min2019spair} & 6,179 \\

ChessBench~\cite{ruoss2024chess} & 61,854 &
POP909-CL~\cite{yao2026bachi,wang2020pop909} & 21 &
FUNSD~\cite{jaume2019funsd} & 6,285 &
SpatialSense~\cite{yang2019spatialsense} & 5,575 \\

CLadder~\cite{jin2023cladder} & 40,442 &
RAGTruth~\cite{niu2024ragtruth} & 35,213 &
Geo170K~\cite{gao2025gllava} & 6,000 &
TallyQA~\cite{acharya2019tallyqa} & 7,694 \\

CLINC150+OOS~\cite{larson2019clinc} & 21,721 &
SATA-Bench~\cite{xu2026satabench} & 23,620 &
Geometry3K~\cite{lu2021intergps} & 1,721 &
TQA~\cite{kembhavi2017tqa} & 1,266 \\

ContractNLI~\cite{koreeda2021contractnli} & 17,033 &
ToolRet~\cite{shi2025toolret} & 12,898 &
GQA~\cite{hudson2019gqa} & 32,850 &
VSR~\cite{liu2023vsr} & 1,343 \\

CRUXEval~\cite{gu2024cruxeval} & 1,833 &
VAST~\cite{allaway2020vast} & 30,214 &
Harm-C~\cite{pramanick2021momenta} & 1,263 &
Wild6D~\cite{fu2022wild6d} & 884 \\

FinEntity~\cite{tang2023finentity} & 17,866 &
When2Call~\cite{ross2025when2call} & 15,726 &
Harm-P~\cite{pramanick2021momenta} & 1,991 &
& \\

GPQA Diamond~\cite{rein2024gpqa} & 53,109 &
WinoGrande~\cite{sakaguchi2020winogrande} & 18,218 &
HatefulMemes~\cite{kiela2020hatefulmemes} & 8,495 &
& \\

GSM8K~\cite{cobbe2021gsm8k} & 3,787 &
& &
HPatches~\cite{balntas2017hpatches} & 1,015 &
& \\
\midrule
\multicolumn{3}{l}{\textbf{Total text samples}} &
\textbf{1,638,036} &
\multicolumn{3}{l}{\textbf{Total visual samples}} &
\textbf{192,407} \\
\bottomrule
\end{tabular}
\end{table*}

\paragraph{Visual data.}
We construct visual decision samples from the original task formats and annotations. Native binary judgments, multiple-choice questions, and discrete ratings retain their supervision, as in NLVR2, ScienceQA, and Harm-C/Harm-P. Some academic questions are rendered as full-page images, with one input format retained per source question. For structured annotations, highlighted regions in CORD and FUNSD are paired with semantic-category candidates, while RefCOCO and RefCOCOg pair referring expressions with candidate bounding boxes. Mind2Web uses operation goals and annotated positive and negative elements to construct target selection questions. Counts from ADE20K instance masks and selected SAT questions define integer candidates, with nearby values as distractors. HPatches, SPair-71k, and FunKPoint supply geometric, semantic-part, and functional-point correspondences for cross-image matching, respectively. For open-ended questions in CharXiv, InfographicVQA, and RealWorldQA, original answers provide positive examples and GPT-6.1-Sol~\cite{openai2026gpt61sol} generates negatives. A separate model call verifies both using the image, question, and proposed answer, with the intended label hidden. We exclude ambiguous questions, unsupported answers, and negatives equivalent to correct answers, then convert each retained question--answer pair into a binary verification sample.
Finally, we remove SAT counting examples whose source questions appear in other visual components and exclude identified overlaps with Decision Index v0.3 from RealWorldQA and HatefulMemes.

\subsection{Game Demonstrations}
\label{sec:supp-balrog-data}

\begin{table}[t]
\centering
\small
\setlength{\tabcolsep}{6pt}
\renewcommand{\arraystretch}{1.05}
\caption{\textbf{BALROG demonstration data.}
Each sample corresponds to one supervised candidate selection.}
\label{tab:supp-balrog-data}
\begin{tabular}{lrr}
\toprule
Environment & Subtasks & Samples \\
\midrule
BabyAI     & 5  & 40,000  \\
Baba Is AI & 40 & 120,041 \\
MiniHack   & 8  & 123,058 \\
TextWorld  & 3  & 70,971  \\
Crafter    & 1  & 29,799  \\
NetHack    & 1  & 96,565  \\
\midrule
\textbf{Total} & \textbf{58} & \textbf{480,434} \\
\bottomrule
\end{tabular}
\end{table}

We construct 480,434 candidate-selection samples from expert trajectories across the six BALROG~\cite{paglieri2025balrog} environments, covering 58 subtasks. Table~\ref{tab:supp-balrog-data} summarizes the dataset composition.
BabyAI, TextWorld, and Crafter use programmatic experts, while Baba Is AI and NetHack use search-based experts. MiniHack primarily uses programmatic experts, with GPT-6.1-Sol providing demonstrations for CorridorBattle-Dark. We record pre-action observations, executed actions, and environment feedback, then select trajectories based on task completion or game progress. For Crafter, trajectories are selected by milestone attainment and progress, with samples drawn across action situations and task stages. For NetHack, we retain 100 trajectories spanning 13 character roles, each with normalized progress of at least 20\% and fewer than 2,000 original actions. The selected NetHack trajectories are verified through replay.

We convert the selected demonstrations using the same decision interface as during agent interaction, mapping each demonstrated choice to the corresponding candidate to form a one-hot target. Conditional choices within a TextWorld command are counted as separate training samples. The NetHack expert can access the full map, and the Treasure Hunter expert in TextWorld can use the target object's identity. Student requests contain only the task description, agent-visible observations, and interaction history. Finally, we deduplicate samples by input and check label consistency. All training inputs fit within 16,384 tokens.

\subsection{Mobile GUI Demonstrations}
\label{sec:supp-gui-data}

\begin{table}[t]
\centering
\small
\setlength{\tabcolsep}{6pt}
\renewcommand{\arraystretch}{1.05}
\caption{\textbf{Mobile GUI demonstration data.}
Repeats denotes the number of times each sample is used per epoch.
AC and AW denote AndroidControl and AndroidWorld.}
\label{tab:supp-gui-data}
\begin{tabular}{lrr}
\toprule
Source & Samples & Repeats \\
\midrule
AC high-level & 74,576 & 1 \\
AC step-level & 27,078 & 1 \\
AW teachers   & 12,446 & 2 \\
\bottomrule
\end{tabular}
\end{table}

The mobile GUI training data combine AndroidControl human demonstrations and successful AndroidWorld teacher trajectories. Table~\ref{tab:supp-gui-data} reports the sample counts by source and their repetition factors.
AndroidControl samples are constructed from its training split. High-level samples provide the overall task goal, while step-level samples additionally include the instruction for the current step. For each demonstration step, we construct candidates from the observed screen and UI, then map the reference action to a candidate. When several candidates validly match the reference action, we choose the first in a fixed order. Samples without a reliable action mapping, valid instructions, or valid screenshot and UI data are excluded.
We use GPT-6.1-Sol to collect AndroidWorld demonstrations, excluding instances that match an evaluation instance in both task type and initialization seed. We retain 1,011 trajectories with full native reward, covering 102 of the 116 task types. We verify each trajectory's terminal reward, decision-time observations, and correspondence between recorded candidates and executed actions. Only steps with verified action mappings become supervised samples; other executed actions remain in the history used by subsequent steps.

Both sources use the same decision-input representation as during agent interaction. A one-hot target supervises the selected operation and its target element when applicable. Inputs are fitted to a 32,768-token budget by removing the oldest complete history entries when necessary. If the request still exceeds the budget after removing all history, we compress repeated UI fields using a reversible dictionary encoding and refit the input starting from the full history.

\section{Training Details}
\label{sec:supp-training-rl}

\subsection{Supervised Fine-Tuning}
\label{sec:supp-sft-details}

During supervised fine-tuning, the language backbone and decision head are trainable, while the visual encoder and multimodal merger remain frozen. We minimize cross-entropy over candidate distributions, averaging losses equally across examples within each global batch. All runs use AdamW with moment coefficients $(0.9, 0.999)$, weight decay $0.01$, and gradient-norm clipping at $1.0$. Training uses BF16 computation, FP32 gradient reductions, and gradient checkpointing. The learning rate increases linearly over the first 15\% of updates, then follows cosine decay to 10\% of its peak value. Table~\ref{tab:supp-sft-hparams} summarizes the settings.

General decision training uses separate text and image batches, beginning with text-only updates and then alternating the two modalities, with each example used once. Game and GUI adaptation start independently from Jev-Base and each train for one epoch on their respective demonstration mixtures. For GUI adaptation, an epoch includes the sample repetitions specified in Table~\ref{tab:supp-gui-data}. In both adaptation runs, examples are grouped by input length within windows of 8,192 samples, and the resulting global batches are shuffled. Adaptive microbatching and gradient accumulation maintain the specified global batch size, with the final partial batch retained.

\begin{table}[t]
\centering
\small
\setlength{\tabcolsep}{3pt}
\renewcommand{\arraystretch}{1.05}
\caption{\textbf{Supervised fine-tuning settings for general decision training and agent adaptation.}}
\label{tab:supp-sft-hparams}
\begin{tabular}{@{}lccc@{}}
\toprule
Setting & General & Games & GUI \\
\midrule
Initialization
& Qwen3.8-27B & Jev-Base & Jev-Base \\
Global batch
& 256 & 512 & 512 \\
Max. microbatch
& 8 & 8 & 8 \\
Max. input (tokens)
& 8,192 & 16,384 & 32,768 \\
Peak LR
& $2\times10^{-6}$ & $2\times10^{-6}$ & $2\times10^{-6}$ \\
Warm-up steps
& 1,072 & 140 & 74 \\
Updates
& 7,151 & 939 & 248 \\
Epochs
& 1 & 1 & 1 \\
Max. image pixels
& 1,638,400 & 1,638,400 & 1,638,400 \\
\bottomrule
\end{tabular}
\end{table}

\subsection{Reinforcement Learning}
\label{sec:supp-rl-objective}

Reinforcement learning starts from the respective JevAgent-SFT policies for games and mobile GUI control. Each rollout batch contains $B$ initial states, with $G$ trajectories sampled independently from each state. Candidates are sampled from the policy distribution at temperature 1. Terminal rewards are standardized within each group to obtain episode advantages~\cite{shao2024deepseekmath}. Each conditional choice contributes a clipped policy loss based on the ratio of its current-policy probability to its behavior-policy probability~\cite{schulman2017proximal}. The full-trajectory objective averages conditional-choice losses within each environment action, averages action losses within each episode, and gives episodes equal weight within each group.

For online policy updates, we subsample environment actions from nonzero-advantage trajectories using the importance scores $s_{i,t}$ defined in the main paper. We multiply these scores by a common scaling factor to obtain inclusion probabilities $p_{i,t}$, constrained to $[p_{\min},1]$ for eligible actions. The lower bound $p_{\min}$ limits inverse-probability weights to $1/p_{\min}$. The scaling factor is determined by bisection to target an expected retention ratio of $\rho$ over all environment actions in the original rollout batch, when feasible under the probability bounds and the number of eligible actions. Actions are sampled independently using Bernoulli draws, retaining all conditional choices and their complete inputs for each selected action. The mean loss of these choices is weighted by $1/p_{i,t}$~\cite{horvitz1952generalization}, using the final inclusion probability, which remains fixed during the policy update. Normalization retains the original action counts $T_i$ and group size $G$, including the zero-advantage trajectories in the group count.

Parameter freezing, numerical precision, and gradient clipping follow the SFT settings. We use AdamW with a constant learning rate of $10^{-6}$ and zero weight decay, performing one pass over the sampled online decisions per update. Table~\ref{tab:supp-rl-hparams} summarizes the settings.

\begin{table}[t]
\centering
\small
\setlength{\tabcolsep}{4pt}
\renewcommand{\arraystretch}{1.05}
\caption{\textbf{Reinforcement learning settings for the main experiments.}
The batch size is 8 for Crafter and 16 otherwise.}
\label{tab:supp-rl-hparams}
\begin{tabular}{lcc}
\toprule
Setting & Games & GUI \\
\midrule
Learning rate
& $10^{-6}$ & $10^{-6}$ \\
Batch size $B$
& 16 & 16 \\
Group size $G$
& 8 & 16 \\
Ratio clipping $\epsilon$
& 0.2 & 0.2 \\
Max. microbatch
& 2 & 1 \\
Max. input (tokens)
& 16,384 & 32,768 \\
Retention ratio $\rho$
& 0.25 & 0.25 \\
Min. probability $p_{\min}$
& 0.05 & 0.05 \\
\bottomrule
\end{tabular}
\end{table}

\section{Additional Experimental Results}
\label{sec:supp-additional-results}

\subsection{Evaluation Details}
\label{sec:supp-evaluation}

For BALROG, normalized progress is first averaged over episodes within each subtask, then equally across subtasks within each environment. For AndroidControl, we follow the action-matching criteria of MobileRL~\cite{xu2026mobilerl} to evaluate complete actions under high-level task instructions. The predicted operation type must match the reference. For clicks and long presses, the reference point must lie within the selected target's pixel bounds, including the boundary. Scroll directions and application names require exact matches. Input text is evaluated using case-insensitive word-set F1 after whitespace tokenization and is considered correct when $F_1 > 0.5$. Technical failures remain in the evaluation denominator.
AndroidWorld uses a fixed evaluation suite with seed 30 and one instance for each of the 116 task types. We report task success rate, counting only fully completed tasks as successes. All 116 instances remain in the denominator, including episodes that fail because of system errors. 

\subsection{Decision Index Text Results}
\label{sec:supp-index-text}

Table~\ref{tab:supp-index-text} reports the results of four 27B models on all 43 benchmarks in the public Text suite of Decision Index v0.3~\cite{decisionindex2026}. The table presents each benchmark's native metric multiplied by 100. Among these benchmarks, 37 contribute to the five capability-area scores and the overall index through chance correction and weighted aggregation; the remaining six are auxiliary benchmarks excluded from aggregation. Compared with Qwen3.8-SFT, which uses the same backbone and general training data, Jev-Base improves on 32 of the 37 contributing benchmarks. Its gains include 7.58 points on MuSR, 5.15 on GSM8K, 4.78 on BBH, and 2.60 on When2Call, demonstrating improvements across reasoning and tool-use tasks. These gains are not uniform across benchmarks: Qwen3.8-SFT performs better on iSarcasmEval and HellaSwag, while PPLX-v1.1 leads on GPQA Diamond and CRUXEval.

\begin{table*}[p]
\centering
\small
\setlength{\tabcolsep}{5pt}
\renewcommand{\arraystretch}{1.0}
\caption{\textbf{Detailed results on the public Text suite of Decision Index v0.3.}
All models have 27B parameters. Scores use the listed native metrics and are multiplied by 100.}
\label{tab:supp-index-text}
\begin{tabular}{lrlrrrr}
\toprule
Benchmark & $N$ & Metric & Qwen3.8 & Qwen3.8-SFT & PPLX-v1.1 & Jev-Base \\
\midrule
\multicolumn{7}{@{}l}{\textbf{Knowledge \& Reasoning}} \\
GPQA Diamond~\cite{rein2024gpqa} & 196 & Acc. & 46.43 & 52.04 & \textbf{57.14} & 54.08 \\
GSM8K~\cite{cobbe2021gsm8k} & 2,638 & Acc. & 37.60 & 70.17 & \textbf{76.42} & 75.32 \\
ChessBench~\cite{ruoss2024chess} & 5,000 & Acc. & 16.66 & 32.90 & 17.70 & \textbf{33.62} \\
MuSR~\cite{sprague2024musr} & 752 & Acc. & 61.70 & 67.29 & 70.35 & \textbf{74.87} \\
SATA-Bench~\cite{xu2026satabench} & 1,650 & Case acc. & 23.39 & 37.45 & 28.24 & \textbf{39.82} \\
CRUXEval~\cite{gu2024cruxeval} & 570 & Acc. & 56.84 & 73.86 & \textbf{85.79} & 82.28 \\
CLadder~\cite{jin2023cladder} & 5,000 & Acc. & 61.88 & 96.44 & 79.56 & \textbf{96.98} \\
HLE~\cite{hle2026benchmark} & 501 & Acc. & 11.60 & 15.40 & \textbf{16.40} & 16.00 \\
MMLU-Pro~\cite{wang2024mmlupro} & 12,032 & Acc. & 59.25 & 68.36 & \textbf{70.99} & 70.70 \\
BBH~\cite{suzgun2023bbh} & 5,507 & Acc. & 69.93 & 84.60 & 84.00 & \textbf{89.38} \\
WinoGrande~\cite{sakaguchi2020winogrande} & 1,267 & Acc. & 79.72 & 91.87 & 92.50 & \textbf{92.90} \\
\midrule
\multicolumn{7}{@{}l}{\textbf{Language Understanding}} \\
ContractNLI~\cite{koreeda2021contractnli} & 123 & Macro F1 & 75.36 & 77.58 & 78.42 & \textbf{80.30} \\
ANLI~\cite{nie2020anli} & 3,200 & Macro F1 & 66.92 & 72.79 & \textbf{74.41} & 74.16 \\
HellaSwag~\cite{zellers2019hellaswag} & 10,042 & Acc. & 93.11 & \textbf{94.83} & 93.29 & 94.11 \\
ACOS~\cite{cai2021acos} & 1,565 & Review F1 & 20.66 & 57.89 & 28.43 & \textbf{59.22} \\
FinEntity~\cite{tang2023finentity} & 979 & Macro F1 & 79.35 & 94.23 & \textbf{95.27} & 94.31 \\
iSarcasmEval~\cite{abu2022isarcasmeval} & 4,600 & Sarcasm F1 & 45.83 & 64.98 & \textbf{71.04} & 62.06 \\
VAST~\cite{allaway2020vast} & 3,006 & Macro F1 & 51.74 & \textbf{81.89} & 76.71 & 80.90 \\
NLI4CT~\cite{jullien2023nli4ct} & 5,500 & Macro F1 & 78.23 & 84.11 & 84.93 & \textbf{86.50} \\
RAGTruth~\cite{niu2024ragtruth} & 2,700 & Hallucination F1 & 55.81 & 85.92 & 83.34 & \textbf{86.42} \\
\midrule
\multicolumn{7}{@{}l}{\textbf{Retrieval \& Classification}} \\
BANKING77~\cite{casanueva2020banking77} & 3,080 & Macro F1 & 76.87 & \textbf{82.67} & 80.49 & 81.88 \\
CLINC150+OOS~\cite{larson2019clinc} & 5,500 & Macro F1 & 85.79 & 94.94 & 91.49 & \textbf{95.21} \\
BRIGHT~\cite{su2025bright} & 220 & nDCG@10 & 50.28 & 47.97 & \textbf{50.86} & 48.88 \\
Amazon ESCI~\cite{reddy2022esci} & 5,000 & Macro F1 & 53.02 & 61.88 & 60.48 & \textbf{62.43} \\
PhishNChips~\cite{phishnchips2026} & 2,000 & Acc. & 73.45 & 79.90 & 73.10 & \textbf{81.70} \\
HoVer~\cite{jiang2020hover} & 4,000 & Acc. & 73.25 & 89.75 & 74.08 & \textbf{90.22} \\
\midrule
\multicolumn{7}{@{}l}{\textbf{Tools \& Automation}} \\
BFCL~\cite{patil2025bfcl} & 1,694 & Case acc. & 97.46 & 97.23 & 97.23 & \textbf{97.52} \\
ToolRet~\cite{shi2025toolret} & 685 & nDCG@10 & 66.59 & 68.52 & 67.79 & \textbf{68.66} \\
API-Bank~\cite{li2023apibank} & 508 & Acc. & 83.00 & 87.15 & 85.77 & \textbf{87.94} \\
Home appliances~\cite{decisionindex2026} & 88 & Case acc. & 48.86 & 96.59 & 80.68 & \textbf{97.73} \\
When2Call~\cite{ross2025when2call} & 3,652 & Acc. & 76.29 & 77.96 & 73.69 & \textbf{80.56} \\
\midrule
\multicolumn{7}{@{}l}{\textbf{Arts \& Human Taste}} \\
BPoMP~\cite{abdibayev2021bpomp} & 5,000 & Acc. & 90.60 & 94.48 & 95.22 & \textbf{96.26} \\
Humicroedit~\cite{hossain2020humicroedit} & 2,628 & Acc. & 60.35 & 60.73 & 61.26 & \textbf{62.56} \\
POP909-CL~\cite{yao2026bachi,wang2020pop909} & 2,000 & Acc. & 7.54 & 66.28 & 57.01 & \textbf{72.35} \\
cfcolor~\cite{odonovan2014cfcolor} & 5,000 & Acc. & 61.46 & 65.28 & 64.70 & \textbf{65.48} \\
Habermas Machine~\cite{tessler2024habermas} & 1,676 & Acc. & 42.36 & 42.60 & 42.30 & \textbf{46.12} \\
New Yorker~\cite{hessel2023newyorker} & 528 & Acc. & 69.32 & \textbf{78.22} & 75.00 & 77.84 \\
\midrule
\multicolumn{7}{@{}l}{\textbf{Auxiliary Benchmarks}} \\
RouterBench~\cite{hu2024routerbench} & 10,000 & Quality & \textbf{79.92} & 79.88 & 79.83 & 79.75 \\
SGD/SGD-X~\cite{rastogi2020sgd,lee2022sgdx} & 2,500 & Macro F1 & 53.91 & 50.06 & 33.42 & \textbf{55.56} \\
MMLU~\cite{hendrycks2021mmlu} & 14,033 & Acc. & 81.93 & 85.65 & \textbf{87.74} & 87.29 \\
ARC-Easy~\cite{clark2018arc} & 2,376 & Acc. & 98.70 & 99.07 & \textbf{99.33} & 99.07 \\
ARC-Challenge~\cite{clark2018arc} & 1,172 & Acc. & 96.33 & 96.59 & \textbf{97.01} & 96.84 \\
SimpleBench~\cite{simplebench} & 10 & Acc. & 20.00 & 30.00 & 50.00 & \textbf{60.00} \\
\bottomrule
\end{tabular}
\end{table*}

\subsection{Qualitative Results}
\label{sec:supp-qualitative}

\begin{figure*}[p]
    \centering
    \includegraphics[
        width=\textwidth,
        height=0.90\textheight,
        keepaspectratio
    ]{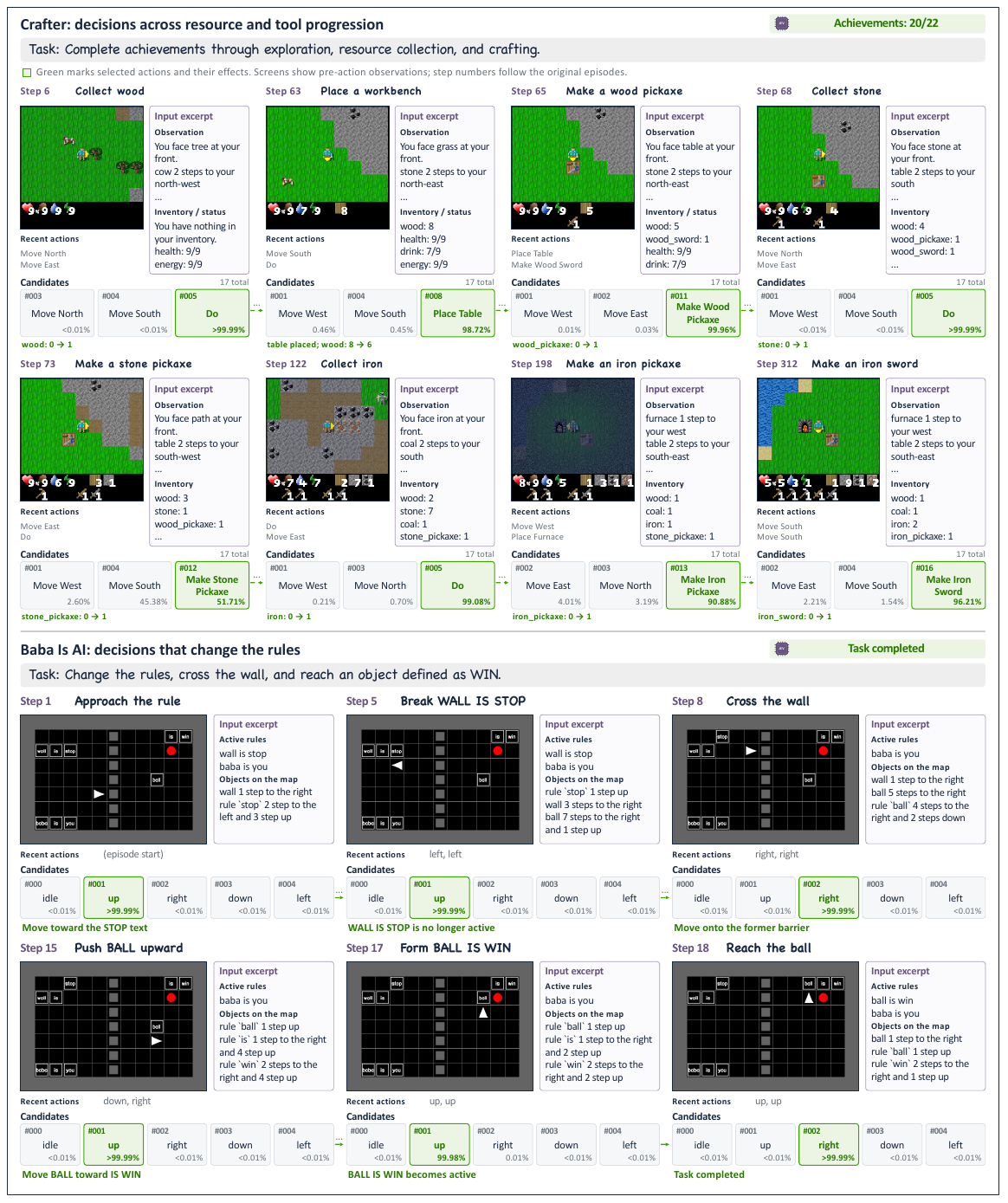}
    \caption{\textbf{Qualitative examples in Crafter (top) and Baba Is AI (bottom).}
    Selected steps show pre-action observations, input excerpts, and candidate probabilities. Crafter displays three of 17 candidates, while Baba Is AI displays all five. Green marks selected actions and their effects. Step numbers follow the original episodes; probabilities are normalized over the full candidate set.}
    \label{fig:supp-game-cases}
\end{figure*}

Figure~\ref{fig:supp-game-cases} (top) presents eight selected decisions from a 389-action Crafter episode that unlocks 20 of 22 achievements. The sequence covers resource collection, workbench placement, and the crafting of wooden, stone, and iron equipment. The observations and inventory show the prerequisites for later actions: a wooden pickaxe is available before stone collection, and iron equipment is crafted with the required materials and nearby facilities. These selected decisions illustrate how direct candidate selection supports resource accumulation and tool progression during long-horizon interaction.

Figure~\ref{fig:supp-game-cases} (bottom) presents six selected decisions from an 18-action successful episode in Baba Is AI. The agent breaks \texttt{WALL IS STOP}, crosses the wall, and moves the \texttt{BALL} word tile to form \texttt{BALL IS WIN}, before reaching the ball to complete the task. Although the candidate set remains fixed at five actions, the active rules and object positions change throughout the episode. This example illustrates how successive candidate choices coordinate rule manipulation and navigation to establish the conditions for task completion.

\begin{figure*}[p]
    \centering
    \includegraphics[
        width=\textwidth,
        height=0.90\textheight,
        keepaspectratio
    ]{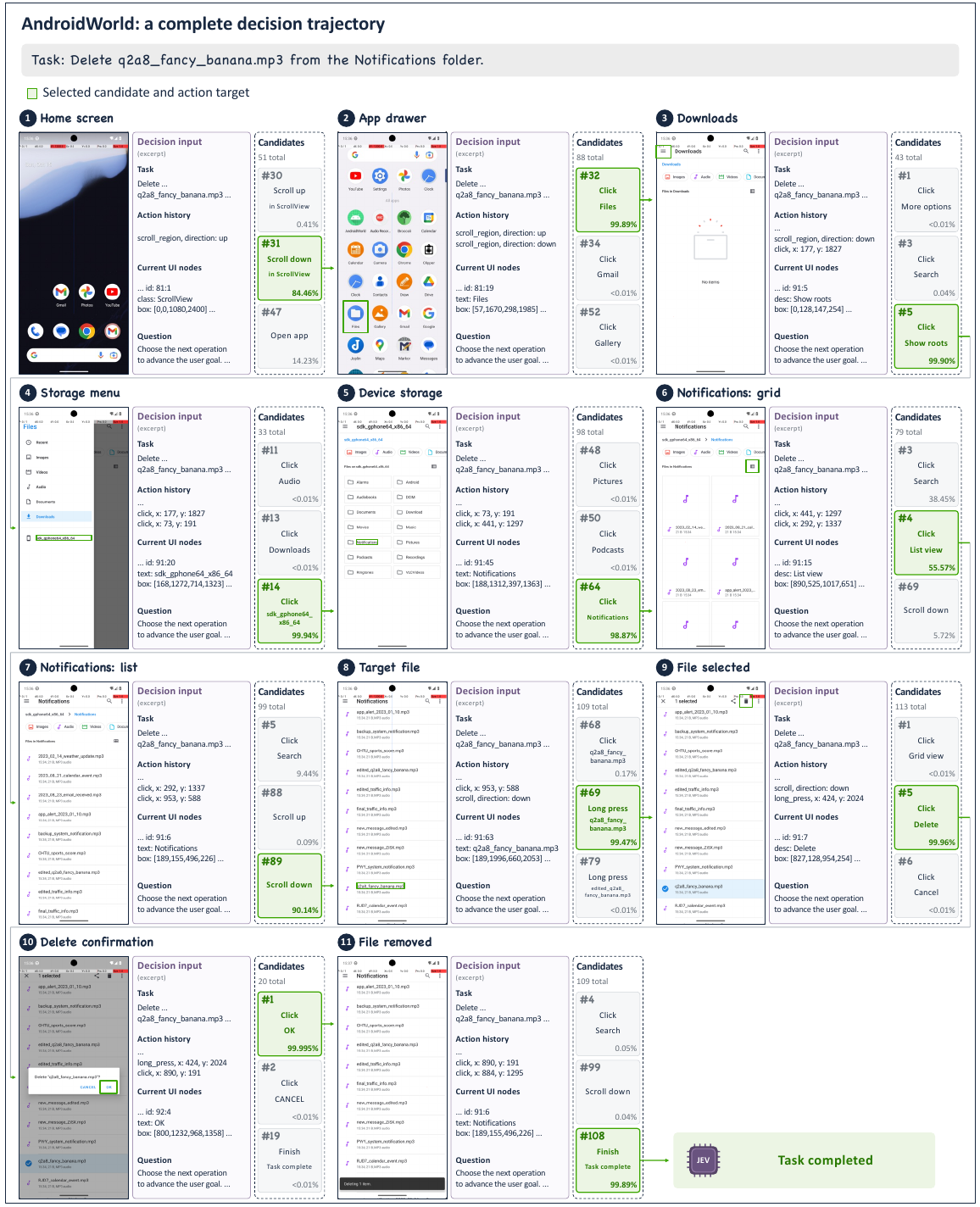}
    \caption{\textbf{File deletion in AndroidWorld.}
    Each displayed decision includes the pre-action screenshot, input excerpts, and three candidate options. Green marks the selected option and its target when applicable. Probabilities are normalized over the full candidate set.}
    \label{fig:supp-gui-case}
\end{figure*}

Figure~\ref{fig:supp-gui-case} presents 11 decisions from an AndroidWorld file-deletion task, including the final \texttt{Finish} decision. Candidate sets vary with the interface, ranging from 20 to 113 options in the displayed states. The agent navigates to the Notifications folder, switches to list view, and scrolls to locate the requested file. At step 8, the displayed candidates distinguish both the operation and its target: clicking the requested file, long-pressing it, and long-pressing a similarly named file. The agent selects the long press on the requested file, then deletes it, confirms the operation, and selects \texttt{Finish} after the interface updates. This sequence illustrates goal-directed multistep execution through candidate selection, coordinating navigation, target selection, and task termination.

\end{document}